\documentclass[11pt]{article}
\usepackage[T1]{fontenc}
\usepackage{lmodern,amsmath,amssymb,amsthm,mathtools}
\usepackage[margin=1in]{geometry}
\usepackage[colorlinks=true,linkcolor=blue,citecolor=blue,urlcolor=blue]{hyperref}
\hypersetup{pdftitle={Linear Regret for Oja's Algorithm under Oblivious Rank-One Rewards},pdfauthor={Zhijie Zheng}}
\newtheorem{theorem}{Theorem}
\newtheorem{lemma}[theorem]{Lemma}
\newtheorem{proposition}[theorem]{Proposition}
\newtheorem{corollary}[theorem]{Corollary}
\theoremstyle{remark}
\newcommand{\R}{\mathbb R}
\newcommand{\tr}{\operatorname{tr}}
\newcommand{\rank}{\operatorname{rank}}
\newcommand{\Reg}{\operatorname{Reg}}
\newcommand{\norm}[1]{\left\lVert #1\right\rVert}
\DeclareMathOperator{\arcosh}{arcosh}
\title{Linear Regret for Oja's Algorithm\\under Oblivious Rank-One Rewards}
\author{Zhijie Zheng}
\date{December 2026}
\begin{document}
\maketitle
\begin{abstract}
We prove Garber's conjecture that Oja's algorithm for online principal component analysis can incur linear regret even when the rewards are fixed before initialization. For each horizon $T\ge4$ and each nonnegative constant stepsize chosen for that horizon, we construct a deterministic sequence of bounded rank-one positive semidefinite rewards in dimension two. Under uniform initialization, this sequence gives regret at least $cT$ with probability at least $1/2$ and expected regret at least $cT$, for a universal $c>0$. For each fixed positive stepsize, a periodic sequence forces asymptotically linear regret from every initial direction. At small stepsizes we use a return cycle whose length grows inversely with the stepsize. Oja returns to its initial line on each cycle, while one fixed direction outgains it by a constant per round on average, uniformly over small stepsizes. The construction also yields linear regret for every schedule $\eta_t=\gamma t^{-\alpha}$ with $\gamma>0$ and $0<\alpha<1$.
\end{abstract}

\section{Introduction}
In online principal component analysis (PCA), a learner chooses a unit vector before each reward matrix is revealed. Its regret compares its cumulative quadratic gain with that of the best fixed direction in hindsight. Matrix-based methods achieve sublinear regret on arbitrary bounded positive semidefinite rewards \cite{nie2016}. Oja's algorithm \cite{oja1982} stores a single vector and takes one matrix--vector product per round. When the reward matrices share an eigenbasis, a suitable stepsize gives this update sublinear regret with high probability over a uniformly random initial direction \cite{garber2023,garber2025}. Can Oja retain that guarantee for an arbitrary sequence of rank-one rewards fixed in advance?

The timing of the adversary's choice matters. An adversary that sees the initial vector can repeatedly reward a direction orthogonal to it. Oja stays at its starting vector and earns zero, while the rewarded direction earns one per round. Garber \cite{garber2019} raised the question for adversarial online PCA and later conjectured that linear regret can also occur when the adversary chooses the sequence before seeing the initialization \cite[Section~3.3, Conjecture~1]{garber2023}. Theorem~\ref{thm:finite} proves this for every horizon $T\ge4$ and every constant stepsize $\eta\ge0$, using only planar rewards $x_tx_t^\top$ with $0<\norm{x_t}\le1$. For each pair $(T,\eta)$, the constructed sequence gives both linear expected regret and linear regret with probability at least one half under uniform initialization. The constant in both bounds is independent of $T$ and $\eta$.

A four-round example shows why tuning the stepsize to the horizon is the central difficulty. Present the two coordinate projectors in succession, followed by the two projectors of a basis rotated by $45^\circ$. Each orthogonal pair returns Oja to its starting line. At every fixed positive stepsize $\eta$, repeating these four rewards yields linear regret from every initialization (Proposition~\ref{prop:large}). But the average regret per round over complete cycles is of order $\eta$ as $\eta\to0$. Choosing $\eta=T^{-1/2}$ therefore gives only $O(\sqrt T)$ regret on this sequence.

To keep the average regret bounded away from zero at small stepsizes, we lengthen the cycle. We repeat each of three noncommuting rank-one reward matrices for $\lceil5/\eta\rceil$ rounds. After three passes through these blocks the ordered product of the update matrices is a scalar multiple of the identity. Every initial line returns, and the scalar fixes the total logarithmic growth of the unnormalized iterate, which bounds Oja's gain. A top eigenvector of the reward sum serves as the same comparator on every return cycle. Its average gain per round exceeds Oja's by a positive constant independent of the small stepsize. When the horizon is too short for a full return, a single repeated, suitably scaled reward suffices for the finite-horizon lower bound.

For each fixed $\eta>0$, one periodic sequence gives asymptotically linear regret for every initial direction (Corollary~\ref{cor:allpositive}). For predetermined vanishing stepsizes satisfying the growth and local regularity conditions of Theorem~\ref{thm:varying}, we adjust the reward magnitudes to preserve the return identity. The resulting lower bound applies, in particular, to $\eta_t=\gamma t^{-\alpha}$ for every $\gamma>0$ and $0<\alpha<1$. The planar regret bounds extend to all dimensions $n\ge2$.

\paragraph{Related work.}
Other updates can control cumulative regret under adversarial rewards. Examples include Follow the Compressed Leader \cite{ftcl} and the rank-one sketch of matrix multiplicative weights \cite{carmon2019}. Positive results for Oja itself exploit structure in the stream, including stochastic sampling \cite{ftcl,gu2026} and perturbed stochastic inputs \cite{marinov2018}. Price and Xun \cite{price2024} study adversarial streams under a spectral-ratio assumption. They bound the error of the final estimated direction. Here the learner is scored on the direction it plays before each reward arrives.

\section{Model and results}
For symmetric matrices, $B\preceq C$ denotes the Loewner order, and $\norm{\cdot}$ is the Euclidean vector norm or spectral matrix norm. At round $t$, the learner plays $q_t\in\R^2$ with $\norm{q_t}=1$, receives gain $q_t^\top B_tq_t$, and updates by
\begin{equation}\label{eq:oja}
 q_{t+1}=\frac{(I+\eta B_t)q_t}{\norm{(I+\eta B_t)q_t}},\qquad \eta\ge0.
\end{equation}
All rewards satisfy $0\preceq B_t\preceq I$. Therefore the update is always well defined. Normalizing at each round or only when playing gives the same played vectors. Static regret is
\begin{equation}\label{eq:regret}
 \Reg_T=\lambda_{\max}\!\left(\sum_{t=1}^T B_t\right)
       -\sum_{t=1}^T q_t^\top B_tq_t.
\end{equation}
An oblivious stream is fixed before the realized initialization is known. It may depend on the algorithm's fixed stepsize and the horizon.

\begin{theorem}[Finite-horizon lower bound for constant stepsizes]\label{thm:finite}
There is a universal constant $c>0$ such that for every integer $T\ge4$ and every $\eta\ge0$, there is a deterministic sequence $B_1,\ldots,B_T\in\R^{2\times2}$ satisfying
\[
 0\preceq B_t\preceq I,\qquad \rank(B_t)=1\quad(1\le t\le T),
\]
independent of the realized initialization, such that Oja \eqref{eq:oja} initialized uniformly on the unit circle satisfies
\[
 \mathbb P\{\Reg_T\ge cT\}\ge\tfrac12,\qquad \mathbb E[\Reg_T]\ge cT.
\]
The stepsize may be chosen as a function of $T$.
\end{theorem}

Uniform initialization on the circle is equivalent to normalizing a planar standard Gaussian. The next result gives an explicit periodic construction for small positive stepsizes. The universal constant $\lambda>0$ is determined by the three matrices in Lemma~\ref{lem:factors}, and $\eta_0$ is specified in Section~\ref{sec:small}.

\pagebreak[3]
\begin{theorem}[Periodic failure for small positive stepsizes]\label{thm:periodic}
For every $0<\eta\le\eta_0$, set $m=\lceil5/\eta\rceil$ and $L=9m$. There are three nonzero rank-one matrices $R_1,R_2,R_3$ in $[0,I]$ such that the infinite stream consisting of $m$ copies of $R_1$, then $m$ copies of $R_2$, then $m$ copies of $R_3$, repeated forever, satisfies
\[
 q_{t+L}=-q_t\quad(t\ge1),\qquad
 \Reg_{kL}\ge \frac{\lambda}{20}\,kL
 \quad\text{for all }k\ge1
\]
for every unit initialization $q_1$. The forcing period is $3m$; $L$ is a return period for the played projector. The sequence depends on $\eta$, but not on $q_1$.
\end{theorem}

\begin{corollary}[Every positive constant stepsize]\label{cor:allpositive}
There is a universal $c_{\rm per}>0$ such that, for every fixed $\eta>0$, a deterministic periodic sequence of nonzero rank-one rewards in $[0,I]$ satisfies
\[
 \liminf_{T\to\infty}\frac{\Reg_T}{T}\ge c_{\rm per}
\]
from every nonzero initialization. The stream and its period may depend on $\eta$.
\end{corollary}

Corollary~\ref{cor:law} extends both finite-horizon bounds to any fixed initialization law when that law is known to the adversary. Lemma~\ref{lem:embedding} extends the regret bounds to all dimensions $n\ge2$.

\section{An exact three-factor identity}
\begin{lemma}\label{lem:factors}
Define
\begin{equation}\label{eq:S}
 S_1=\begin{pmatrix}2&1\\1&1\end{pmatrix},\qquad
 S_2=\begin{pmatrix}1&-2\\-2&5\end{pmatrix},\qquad
 S_3=\begin{pmatrix}3&0\\0&1/3\end{pmatrix}.
\end{equation}
These matrices are symmetric positive definite with determinant one. Their product $P=S_3S_2S_1$ satisfies $P^3=-I$. If $A_i=\log S_i$ is the real symmetric principal logarithm, then $A_i$ has eigenvalues $\pm a_i$, where
\[
 a_1=\arcosh(3/2),\qquad a_2=\arcosh(3),\qquad a_3=\log3,
 \qquad 0<a_i<2.
\]
Moreover $\lambda:=\lambda_{\max}(A_1+A_2+A_3)>0$.
\end{lemma}
\begin{proof}
The leading principal minors establish positive definiteness, and direct multiplication gives
\[
 P=\begin{pmatrix}0&-3\\1/3&1\end{pmatrix},\qquad
 P^2=\begin{pmatrix}-1&-3\\1/3&0\end{pmatrix},\qquad P^3=-I.
\]
A determinant-one SPD matrix with eigenvalues $e^{\pm a}$ has trace $2\cosh a$. This proves the formulas for $a_i$. The inequalities $\cosh2>3$ and $e^2>3$ give $a_i<2$.

Put
\[
 b_1=\frac{2\arcosh(3/2)}{\sqrt5},\qquad
 b_2=\frac{\arcosh3}{\sqrt8}.
\]
The spectral calculus yields
\[
 A_1=b_1\begin{pmatrix}1/2&1\\1&-1/2\end{pmatrix},\quad
 A_2=b_2\begin{pmatrix}-2&-2\\-2&2\end{pmatrix},\quad
 A_3=(\log3)\begin{pmatrix}1&0\\0&-1\end{pmatrix}.
\]
Consequently
\begin{equation}\label{eq:lambda}
 \lambda=\sqrt{(b_1/2-2b_2+\log3)^2+(b_1-2b_2)^2}.
\end{equation}
For strict positivity, $\cosh(\sqrt5/2)\ge1+5/8>3/2$ implies $b_1<1$. Also $\cosh(3/2)<3$: the terms of its power series after the constant have first term $9/8$ and successive ratios at most $3/16$, so their sum is at most $18/13<2$. Hence $2b_2>3/(2\sqrt2)>1$. The off-diagonal entry $b_1-2b_2$ is nonzero, proving $\lambda>0$ without numerical estimation.
\end{proof}

For orientation, $\lambda\approx0.4780781623$. None of the arguments uses this approximation.

\section{The small stepsize construction}\label{sec:small}
Set $\eta_0=\min\{1/10,\lambda/40\}$. Fix $0<\eta\le\eta_0$ and $m=\lceil5/\eta\rceil$. Define
\begin{equation}\label{eq:B}
 R_i=\frac{\exp((A_i+a_iI)/m)-I}{\eta},\qquad i=1,2,3,
 \qquad a=a_1+a_2+a_3.
\end{equation}

\begin{lemma}[Admissibility and return]\label{lem:return}
Each $R_i$ in \eqref{eq:B} is nonzero rank-one PSD and bounded by $I$. The product of the Oja update matrices over $L=9m$ rounds of the stated stream is $-e^{3a}I$.
\end{lemma}
\begin{proof}
The eigenvalues of $A_i+a_iI$ are $0$ and $2a_i$. Thus the eigenvalues of $R_i$ are $0$ and $(e^{2a_i/m}-1)/\eta>0$. Since $m\ge5/\eta$, $a_i<2$, and $\eta\le1/10$,
\[
 \frac{2a_i}{m}<\frac45\eta\le \eta-\frac{\eta^2}{2}\le\log(1+\eta).
\]
It follows that $\norm{R_i}\le1$. In particular $R_i=x_ix_i^\top$ for a nonzero vector $x_i$ of norm at most one.

For each block,
\[
 (I+\eta R_i)^m=e^{A_i+a_iI}=e^{a_i}S_i.
\]
Therefore the product over $3m$ rounds is $e^aP$, and over $9m$ rounds it is $e^{3a}P^3=-e^{3a}I$. This identity proves $q_{L+1}=-q_1$ for every direction. Since the forcing is also $L$-periodic and every normalized update is odd, induction gives $q_{t+L}=-q_t$ for every $t\ge1$.
\end{proof}

\begin{lemma}[Gain bounds over a return period]\label{lem:gain}
For every unit initialization, the learner's gain over one $L=9m$ return period is at most
\[
 \frac{3a}{\eta}+\frac{9m\eta}{2},
\]
whereas the best fixed unit vector gains at least $3(a+\lambda)/\eta$.
\end{lemma}
\begin{proof}
If $\norm q=1$, $0\preceq B\preceq I$, and $h=q^\top Bq\in[0,1]$, then
\[
 \norm{(I+\eta B)q}\ge q^\top(I+\eta B)q=1+\eta h.
\]
The scalar inequality $\log(1+s)\ge s-s^2/2$ for $s\ge0$ gives
\begin{equation}\label{eq:logbound}
 \log\norm{(I+\eta B)q}\ge\eta h-\frac{\eta^2}{2}.
\end{equation}
The normalization factors telescope: the product of their norms is the norm of the full unnormalized update product applied to $q_1$. Lemma~\ref{lem:return} therefore makes their logarithmic sum exactly $3a$. Summing \eqref{eq:logbound} proves the learner bound.

For symmetric $X\succeq0$, the spectral calculus gives $e^X-I\succeq X$. Applied to \eqref{eq:B}, this yields
\[
 m\sum_{i=1}^3R_i\succeq\frac{A_1+A_2+A_3+aI}{\eta}.
\]
Each $R_i$ occurs $3m$ times in a return period, so monotonicity of the largest eigenvalue gives the comparator bound.
\end{proof}

\begin{proof}[Proof of Theorem~\ref{thm:periodic}]
Subtract the two bounds in Lemma~\ref{lem:gain}. Since $m\eta\le5+\eta\le51/10$ and $\eta\le\lambda/40$,
\begin{align*}
 \frac{\Reg_L}{L}
 &\ge \frac{\lambda}{3m\eta}-\frac\eta2
 \ge\frac{10\lambda}{153}-\frac{\lambda}{80}
 >\frac{\lambda}{20}.
\end{align*}
The last inequality is the rational inequality $10/153-1/80>1/20$.
The projector returns exactly, so the learner's gain repeats. The matrix sum repeats as well, so a single fixed comparator maximizes the gain over every integer number of complete return periods. This proves the result for $kL$.
\end{proof}

\section{Large stepsizes and finite horizons}
\begin{proposition}[A four-step cycle]\label{prop:large}
Let $\eta>0$ and $\beta=\eta(2+\eta)$. Set $u=(e_1+e_2)/\sqrt2$ and $v=(-e_1+e_2)/\sqrt2$. Repeating
\begin{equation}\label{eq:four}
 e_1e_1^\top,\quad e_2e_2^\top,\quad uu^\top,\quad vv^\top
\end{equation}
returns every projector after each pair and gives, from every initialization,
\[
 \Reg_{4k}\ge\frac{\beta}{4(1+\beta)}k.
\]
\end{proposition}
\begin{proof}
For any orthonormal pair $r,s$ in the plane,
\[
 (I+\eta ss^\top)(I+\eta rr^\top)=(1+\eta)I.
\]
If $p=|r^\top q|^2$, the learner's gain over the pair is
\[
 p+\frac{1-p}{1+\beta p}
   =1-\frac{\beta p(1-p)}{1+\beta p}.
\]
Every fixed comparator has pair gain one. In \eqref{eq:four}, let $p=|e_1^\top q|^2$ and $s=|u^\top q|^2$ at the cycle start; the first pair resets the direction before the second. Writing $q=(\cos\theta,\sin\theta)$ gives
\[
 p(1-p)+s(1-s)=\frac14.
\]
The two denominators in the pairwise regret formula lie in $[1,1+\beta]$. The four-round regret therefore lies between $\beta/[4(1+\beta)]$ and $\beta/4$. Both the projector and the reward sum repeat. Dividing by four gives average regret of order $\eta$ as $\eta\to0$. An incomplete final cycle changes regret by at most three, since each per-round reward lies in $[0,1]$.
\end{proof}

\begin{proof}[Proof of Corollary~\ref{cor:allpositive}]
For $\eta\le\eta_0$, use Theorem~\ref{thm:periodic}. For $\eta>\eta_0$, use Proposition~\ref{prop:large}. With $\beta_0=\eta_0(2+\eta_0)$, the per-round coefficient is at least $\beta_0/[16(1+\beta_0)]$. In either case, let $L$ be the return period and use the comparator maximizing a complete period. An incomplete final period of length less than $L$ reduces this comparator's regret by at most $L$, since both per-round gains lie in $[0,1]$. Thus the lower limit is at least
\[
 c_{\rm per}=\min\{\lambda/20,\beta_0/[16(1+\beta_0)]\}>0.
\]
\end{proof}

\begin{proof}[Proof of Theorem~\ref{thm:finite}]
Write $\beta_0=\eta_0(2+\eta_0)$ and set
\[
 c_*=\min\left\{\frac{\beta_0}{32(1+\beta_0)},\frac{\lambda}{40},
                       \frac{1}{46(1+e^2)}\right\},\qquad c=c_*/2.
\]
We first allow trailing zero rewards and show that $\Reg_T\ge c_*T$ with probability at least $1/2$. There are three cases.

\emph{Large stepsize.} If $\eta\ge\eta_0$, use $\lfloor T/4\rfloor$ complete four-step cycles from Proposition~\ref{prop:large} and zero rewards afterwards. For $T\ge4$, these cycles occupy at least $T/2$ rounds. Regret is therefore at least
\[
 \frac{\beta_0}{32(1+\beta_0)}T
\]
for every initialization.

\emph{Small stepsize with a complete long cycle.} If $0<\eta<\eta_0$ and $T\ge L=9\lceil5/\eta\rceil$, use $\lfloor T/L\rfloor$ return periods of Theorem~\ref{thm:periodic}, followed by zeros. These periods again occupy at least $T/2$ rounds, giving regret at least $\lambda T/40$ for every initialization.

\emph{The remaining short horizon.} If $\eta=0$, put $b=1$. Otherwise the remaining case has $0<\eta<\eta_0$ and $T<9\lceil5/\eta\rceil$; put $b=\min\{1,1/(\eta T)\}$. Use $B_t=be_1e_1^\top$ for all $T$ rounds. In the positive-stepsize case,
\[
 \eta T<9\eta\lceil5/\eta\rceil\le45+9\eta<46.
\]
Thus both cases have $b\ge1/46$ and $\eta bT\le1$. Let $p_t=|e_1^\top q_t|^2$. The event $p_1\le1/2$ has probability $1/2$. On this event the squared-coordinate odds obey
\[
 \frac{p_t}{1-p_t}
 =\frac{p_1}{1-p_1}(1+\eta b)^{2(t-1)}
 \le e^{2\eta bT}\le e^2.
\]
This formula includes $p_1=0$. Hence $p_t\le e^2/(1+e^2)$, while the fixed comparator $e_1$ gains $b$ each round. It follows that
\[
 \Reg_T\ge\frac{bT}{1+e^2}\ge\frac{T}{46(1+e^2)}
\]
on that event.

Finally replace any trailing zero rewards in the first two cases by $\varepsilon e_1e_1^\top$, where $\varepsilon=c_*/2\in(0,1)$. Earlier learner gains are unchanged, and adding PSD matrices cannot decrease the best fixed comparator's total gain. The added learner gain is at most $\varepsilon T$. Thus regret remains at least $(c_*/2)T$, and every reward is now nonzero and rank one. In the first two cases the lower bound $cT$ holds for every initialization. In the short-horizon case each round contributes $b(1-p_t)\ge0$ to regret against $e_1$, and with probability at least $1/2$ the total is at least $c_*T$. Taking expectations gives $\mathbb E[\Reg_T]\ge c_*T/2=cT$ in this case as well.
\end{proof}

\begin{corollary}[Any fixed initialization law]\label{cor:law}
Let $\nu$ be any probability law on the unit circle. For every $T\ge4$ and $\eta\ge0$, there is an oblivious deterministic stream of nonzero rank-one rewards in $[0,I]$, allowed to depend on $\nu$, $T$, and $\eta$ but not on the realized sample $q_1\sim\nu$, such that
\[
 \mathbb P_{q_1\sim\nu}\{\Reg_T\ge cT\}\ge\tfrac12,\qquad
 \mathbb E_{q_1\sim\nu}[\Reg_T]\ge cT,
\]
where $c$ is the constant in Theorem~\ref{thm:finite}.
\end{corollary}
\begin{proof}
The first two cases in the proof of Theorem~\ref{thm:finite} already hold for every initialization. In the short-horizon case, the events
\[
 E_j=\{q:|e_j^\top q|^2\le1/2\},\qquad j=1,2,
\]
cover the unit circle because the two squared coordinates sum to one. Therefore at least one index $j$ satisfies $\nu(E_j)\ge1/2$. Choose such an index using the law $\nu$, and use $B_t=be_je_j^\top$ instead. The same odds calculation and regret bound hold on $E_j$. Regret is nonnegative outside $E_j$ as well, giving the same expectation bound. This change is made before the initialization is sampled, so it preserves obliviousness.
\end{proof}

The stream in Corollary~\ref{cor:law} may change with the initialization law. The corollary does not assert that one finite-horizon stream defeats every law or every realized direction. Such a statement would already fail at $\eta=0$ if initialized at a best comparator for that stream.

\subsection{Embedding in any higher dimension}
\begin{lemma}[Regret domination under embedding]\label{lem:embedding}
Let $(B_t)$ be any planar PSD reward stream and let $(\eta_t)$ be any nonnegative stepsizes. Embed $B_t$ as $\widehat B_t=B_t\oplus0$ in $\R^n$, $n\ge2$. If the initial vector has nonzero projection onto the first two coordinates, let $\widetilde q_1$ be its normalized planar projection. At every horizon, the embedded learner's regret is at least the planar learner's regret from $\widetilde q_1$. If the projection is zero, this domination holds for every planar initialization.
\end{lemma}
\begin{proof}
The normalized planar projection evolves by exactly the planar Oja update, since the update preserves the plane and its orthogonal complement. The embedded learner's payoff is the planar payoff multiplied by its current squared projection norm, which lies in $[0,1]$. Since the rewards are PSD, this cannot increase the payoff. The best fixed comparator's payoff is unchanged under zero embedding. If the initial projection is zero, the embedded learner remains in the orthogonal complement and earns zero, which is no more than any planar learner's cumulative PSD gain.
\end{proof}

Consequently the regret conclusions of Theorems~\ref{thm:finite}--\ref{thm:periodic} and Corollaries~\ref{cor:allpositive} and \ref{cor:law} extend to every dimension $n\ge2$ with the same constants. Uniform sphere initialization induces a uniform planar projected direction with probability one. For a general fixed initialization law, push it forward by normalized planar projection, defining that projection arbitrarily on vectors whose planar component is zero, and apply Corollary~\ref{cor:law} to the resulting law. Lemma~\ref{lem:embedding} supplies pointwise domination, including on the zero-projection event. Only the regret conclusions embed automatically: we do not claim $q_{t+L}=-q_t$ for the full vector outside the plane.

\section{Predetermined slowly varying stepsizes}
We next replace $\eta$ in \eqref{eq:oja} by a predetermined deterministic sequence $\eta_t>0$. The adversary may use this prescribed sequence, but it may not use the learner's initialization or iterates. No adaptive or data-dependent stepsize rule is considered.

\begin{theorem}[Vanishing stepsizes with slow local variation]\label{thm:varying}
Suppose a deterministic positive schedule satisfies
\begin{align}
 &\eta_t\longrightarrow0,\qquad t\eta_t\longrightarrow\infty,
 \label{eq:regularity1}\\
 &\max_{\substack{s\in\mathbb Z\\0\le s\le\lceil100/\eta_t\rceil}}
       \left|\frac{\eta_{t+s}}{\eta_t}-1\right|\longrightarrow0.
 \label{eq:regularity2}
\end{align}
There is an oblivious deterministic stream of nonzero rank-one PSD rewards $0\preceq B_t\preceq I$ in dimension two such that variable-stepsize Oja satisfies
\[
 \liminf_{T\to\infty}\frac{\Reg_T}{T}\ge\frac{\lambda}{100}
\]
for every nonzero initialization. The stream may depend on the prescribed schedule. The constant $\lambda/100$ is universal. The starting index $n_1$ in the proof may depend on the schedule. The regret conclusion also holds in every dimension $n\ge2$ by embedding.
\end{theorem}

\begin{corollary}[Polynomially decaying stepsizes]\label{cor:polynomial}
Theorem~\ref{thm:varying} applies to every schedule $\eta_t=\gamma t^{-\alpha}$ with $\gamma>0$ and $0<\alpha<1$.
\end{corollary}
\begin{proof}
The two limits in \eqref{eq:regularity1} are immediate. Uniformly for integers $0\le s\le\lceil100/\eta_t\rceil$,
\[
 \frac{s}{t}\le\frac{100}{\gamma t^{1-\alpha}}+\frac1t\longrightarrow0,
 \qquad \frac{\eta_{t+s}}{\eta_t}=(1+s/t)^{-\alpha}\longrightarrow1.
\]
This proves \eqref{eq:regularity2}.
\end{proof}

\begin{proof}[Proof of Theorem~\ref{thm:varying}]
Set $X_i=A_i+a_iI$, write $a=\sum_i a_i$, and choose a unit top eigenvector $v$ of $\sum_i A_i$. Thus
\[
 v^\top\Bigl(\sum_{i=1}^3X_i\Bigr)v=a+\lambda.
\]
Fix
\[
 \delta=\min\{1/10,\lambda/[4(2a+\lambda)]\}>0.
\]
Choose an integer $n_1$ sufficiently large that for every $n\ge n_1$, $\eta_n\le1$, the maximum in \eqref{eq:regularity2} is at most $\delta$, and $m(n)=\lceil10/\eta_n\rceil$ satisfies
\begin{equation}\label{eq:tailchoice}
 m(n)\ge4,\qquad \frac{288}{m(n)(1-\delta)}\le\lambda.
\end{equation}
The hypotheses imply that one such tail index exists. Set $B_t=e_1e_1^\top$ for $t<n_1$.

Define successive cycle starts recursively by
\[
 h_j=\eta_{n_j},\quad m_j=\lceil10/h_j\rceil,\quad
 L_j=9m_j,\quad n_{j+1}=n_j+L_j.
\]
Since $h_j\le1$,
\begin{equation}\label{eq:windowlength}
 L_j\le90/h_j+9\le99/h_j\le\lceil100/h_j\rceil.
\end{equation}
Every stepsize inside cycle $j$ therefore lies in $[(1-\delta)h_j,(1+\delta)h_j]$.

Put $E_{i,j}=\exp(X_i/m_j)-I$. During cycle $j$, make three passes through $i=1,2,3$, each $i$ held for $m_j$ rounds. At its assigned round $t$, choose
\begin{equation}\label{eq:variableB}
 B_t=\frac{E_{i,j}}{\eta_t}.
\end{equation}
This is a deterministic choice depending only on the prescribed schedule. Each $E_{i,j}$ is nonzero rank-one PSD. Since $m_j\ge4$ and $2a_i<4$, the inequality $e^x-1\le2x$ on $[0,1]$ gives $\norm{E_{i,j}}\le8/m_j$. Therefore
\[
 \norm{B_t}\le\frac{8}{m_j(1-\delta)h_j}
             \le\frac{8}{10(1-\delta)}\le\frac89<1.
\]
The entire stream, including its finite prefix, is admissible.

The essential identity is exact:
\[
 I+\eta_tB_t=e^{X_i/m_j}.
\]
Thus each $m_j$-round block has product $e^{X_i}$, and the product over the whole cycle is
\[
 [e^{X_3}e^{X_2}e^{X_1}]^3=-e^{3a}I.
\]
Every incoming unit direction returns to its negative at the boundary, even though the stepsizes vary within the cycle and the cycle lengths vary with $j$.

Let $c_t=q_t^\top E_{i,j}q_t\ge0$. The same log-norm argument as in Lemma~\ref{lem:gain} gives
\[
 \log\norm{(I+E_{i,j})q_t}
 \ge c_t-\tfrac12\norm{E_{i,j}}^2.
\]
The logarithms sum to exactly $3a$. There are $9m_j$ rounds, each squared norm is at most $64/m_j^2$, and hence
\[
 \sum_{t=n_j}^{n_{j+1}-1}c_t\le3a+\frac{288}{m_j}.
\]
The actual, unweighted learner gain is $c_t/\eta_t$. Its nonnegativity and the stepsize lower bound yield
\begin{equation}\label{eq:variablelearner}
 \sum_{t=n_j}^{n_{j+1}-1}q_t^\top B_tq_t
 \le\frac{3a+288/m_j}{(1-\delta)h_j}.
\end{equation}
On the other hand, $v^\top E_{i,j}v\ge0$ and $E_{i,j}\succeq X_i/m_j$ imply
\begin{equation}\label{eq:variablecomparator}
 \sum_{t=n_j}^{n_{j+1}-1}v^\top B_tv
 \ge\frac{3m_j\sum_i v^\top E_{i,j}v}{(1+\delta)h_j}
 \ge\frac{3(a+\lambda)}{(1+\delta)h_j}.
\end{equation}
The same comparator $v$ is used in every cycle. Subtracting \eqref{eq:variablelearner} from \eqref{eq:variablecomparator}, the cycle's comparator-minus-learner gain is at least
\[
 \frac1{h_j}\left\{
 \frac{3[\lambda-\delta(2a+\lambda)]}{1-\delta^2}
 -\frac{288}{m_j(1-\delta)}\right\}.
\]
The first term in braces is at least $9\lambda/4$; by \eqref{eq:tailchoice}, the subtracted term is at most $\lambda$. The difference is therefore at least $\lambda/h_j$, and \eqref{eq:windowlength} makes it at least $(\lambda/100)L_j$.

It remains to control every horizon, not just cycle boundaries. Choose $j$ so that $n_j\le T+1<n_{j+1}$. Completed cycles occupy $n_j-n_1$ rounds. The finite prefix contributes at least $-(n_1-1)$ against $v$, and the incomplete suffix contributes at least $-L_j$, because each reward difference lies in $[-1,1]$. Since best-comparator regret dominates regret against $v$,
\[
 \Reg_T\ge-(n_1-1)+\frac{\lambda}{100}(n_j-n_1)-L_j.
\]
The hypothesis $t\eta_t\to\infty$ gives
\[
 \frac{L_j}{n_j}\le\frac{90}{n_j\eta_{n_j}}+\frac9{n_j}\longrightarrow0.
\]
Hence $n_j/T\to1$ and $L_j/T\to0$ along arbitrary horizons. Division by $T$ proves the claim. All bounds use the same stream and are uniform in the initialization. Lemma~\ref{lem:embedding} proves the higher-dimensional statement.
\end{proof}

For a fixed pair $(\gamma,\alpha)$, the index at which the tail estimates begin may depend on both parameters. The condition $t\eta_t\to\infty$ guarantees that the unfinished final cycle occupies a vanishing fraction of the horizon. At $\alpha=1$, the product $t\eta_t=\gamma$ is constant and this argument no longer applies.

\section{Mechanism and scope}
The construction separates the largest eigenvalue of an additive matrix sum from the growth of an ordered product. Its noncommutativity is essential: three SPD factors can produce an elliptic product, even though their logarithms have a nonzero symmetric sum. Scalar shifts make the infinitesimal generators PSD and rank one without changing the normalized motion. Exponential block subdivision converts this observation into the exact discrete update \eqref{eq:oja}.

There is also a continuous counterpart. Repeat $A_1,A_2,A_3$ on consecutive unit intervals and solve $Y'=A(t)Y$ from any nonzero matrix $Y_0$. The normalized covariance $\rho=YY^\top/\tr(YY^\top)$ obeys
\[
 \rho'=A\rho+\rho A-2\tr(A\rho)\rho,
 \qquad \frac{d}{dt}\log\tr(YY^\top)=2\tr(A\rho).
\]
The fundamental matrix after nine units is $-I$. Hence every covariance returns, its cumulative gain is zero, and the best fixed density matrix gains $3\lambda$. This observation explains the discrete factors but is not needed to justify their exact properties. The arithmetic anticommutator flow is not matrix exponential weights; the latter's derivative involves a logarithmic-mean operator \cite{quantum2023}.

The adversary in Theorem~\ref{thm:varying} uses the prescribed stepsizes to set the magnitude of each reward. Whether comparable lower bounds hold for the schedule $\eta_t=\gamma/t$, or for stepsizes chosen from the observed data, remains a separate question.

\paragraph{Acknowledgment.}
The author used OpenAI's ChatGPT to revise the abstract and introduction and to help derive and present the expected-regret bound from the finite-horizon construction.

\end{document}